\pdfoutput=1
\documentclass[conference]{IEEEtran}
\IEEEoverridecommandlockouts

\usepackage{cite}
\usepackage{amsmath,amssymb,amsfonts}
\usepackage{booktabs}
\usepackage{colortbl}
\usepackage{multirow}
\usepackage{array}
\usepackage{graphicx}
\usepackage{algorithm}
\usepackage{algorithmic}
\usepackage{textcomp}
\usepackage{xcolor}
\usepackage{url}
\usepackage{balance}
\usepackage{wrapfig}
\usepackage[a4paper,left=13mm,right=13mm,top=19mm,bottom=43mm,columnsep=6.3mm]{geometry}
\usepackage[hidelinks]{hyperref}

\makeatletter
\let\scoreplace@makecaption\@makecaption
\long\def\@makecaption#1#2{%
  \begingroup
  \let\footnotesize\small
  \scoreplace@makecaption{#1}{#2}%
  \endgroup
}
\newcommand{\resulttablecaption}{%
  \let\@makecaption\scoreplace@makecaption
  \setlength{\abovecaptionskip}{1pt}}
\makeatother

\def\BibTeX{{\rm B\kern-.05em{\sc i\kern-.025em b}\kern-.08em
    T\kern-.1667em\lower.7ex\hbox{E}\kern-.125emX}}

\definecolor{bestcell}{HTML}{CDE8E2}
\definecolor{secondcell}{HTML}{FBF0CE}
\newcommand{\best}[1]{\cellcolor{bestcell}{\boldmath\textbf{#1}}}
\newcommand{\secondbest}[1]{\cellcolor{secondcell}\underline{#1}}
\DeclareRobustCommand{\ranklegend}{%
  \begingroup\setlength{\fboxsep}{1pt}%
  \colorbox{bestcell}{\textbf{Bold}}: best mean;\space
  \colorbox{secondcell}{\underline{underline}}: second-best mean.%
  \endgroup}

\newcommand{\method}{ScorePlace}
\newcommand{\ms}[2]{$#1{\pm}#2$}
\newcommand{\tablenumber}[1]{\tablenumberaux#1\relax}
\def\tablenumberaux#1#2\relax{\ifx-#1\textminus#2\else#1#2\fi}
\newcommand{\tablems}[2]{\mbox{\tablenumber{#1}{\scriptsize\textpm\tablenumber{#2}}}}

\begin{document}

\title{\method{}: Physical-Feedback Score-Based Diffusion for Timing-Aware Chip Placement%
  \thanks{Supported by the Natural Sciences and Engineering Research Council of Canada
  (RES0048688, RES0051374, and RES0054326) and Alberta Innovates (RES0053965).
  Code is available at \url{https://github.com/ValleyC/ScorePlace.git}.}}

\author{%
  \IEEEauthorblockN{\href{https://orcid.org/0009-0009-1114-824X}{Ruogu Chen}
    and \href{https://orcid.org/0000-0002-8849-4994}{Jie Han}}
  \IEEEauthorblockA{Department of Electrical and Computer Engineering\\
    University of Alberta, Edmonton, AB, Canada\\
    \href{mailto:ruogu@ualberta.ca}{ruogu@ualberta.ca},
    \href{mailto:jhan8@ualberta.ca}{jhan8@ualberta.ca}}}
\hypersetup{pdfauthor={Ruogu Chen and Jie Han},
  pdftitle={ScorePlace: Physical-Feedback Score-Based Diffusion for Timing-Aware Chip Placement}}

\maketitle

\begin{abstract}
Diffusion-based generative placers take circuit graphs as input and learn the distribution of placement solutions for each circuit. A single learned generative placer can produce diverse layouts
and generalize to circuits unseen during training. Existing methods construct these
distributions from offline synthetic datasets generated by optimizing proxy
objectives such as compactness and wirelength. However, recent benchmarks show
that these proxies correlate weakly with timing after routing.
This paper proposes \method{}, which learns a generative
placement distribution from measured timing feedback without external
training data. \method{} generates its own candidates,
uses inexpensive macro-level features to allocate a fixed
post-global-routing evaluation budget, and weights these candidates according
to Pareto dominance and diversity across measured routed timing, wirelength, and
congestion. A score-based diffusion model then learns
from the resulting feedback-weighted archive. Once trained, the same model can
generate macro placements for unseen circuits or refine macro outputs from
existing placers without retraining. On six ChiPBench designs held out from training, \method{} achieves the best mean post-route worst negative
slack on four designs and total negative slack
on five among all evaluated methods. \method{} also improves both
metrics on all four unseen ICCAD2015 circuits when it refines analytical placements.
\end{abstract}

\begin{IEEEkeywords}
chip placement, timing-driven placement, score-based diffusion, physical-feedback learning, static timing analysis
\end{IEEEkeywords}
\vspace{-12pt}

\section{Introduction}
\label{sec:introduction}

Most existing placement methods optimize proxy metrics such as
\emph{half-perimeter wirelength (HPWL)}~\cite{lin2019dreamplace,liao2023dreamplace4}.
However, the quality of a chip design is judged by its final \emph{power, performance, and area (PPA)}
outcomes after downstream stages such as \emph{clock-tree synthesis (CTS)} and routing~\cite{wang2025chipbench,geng2025lamplace}. ChiPBench quantifies this
mismatch, showing that HPWL correlates strongly with \emph{routed wirelength (rWL)} but weakly with
post-route timing metrics, including \emph{worst negative slack (WNS)} and
\emph{total negative slack (TNS)}~\cite{wang2025chipbench}. A placer that
optimizes only HPWL can therefore perform well at the placement stage but
produce poor post-route timing.

Recent placers reduce this mismatch by taking downstream
signals into the placement stage.
The timing-driven analytical placer DREAMPlace~4.0 reweights nets with
\emph{static timing analysis (STA)} feedback from
OpenTimer~\cite{huang2015opentimer}, although its coordinate updates still
descend through differentiable placement proxies~\cite{lin2019dreamplace,liao2023dreamplace4}.
Path-aware analytical placers convert critical paths into pin-level
forces to optimize each circuit separately~\cite{shi2025efficienttdp}.
AutoDMP~\cite{agnesina2023autodmp} searches placement proxies and
evaluates Pareto candidates downstream, while BBOPlace-Bench~\cite{shi2024bboplace}
benchmarks per-design black-box search. Cross-stage
surrogates instead learn downstream objectives from physically evaluated
training placements. LaMPlace predicts cross-stage metrics to construct a
placement mask~\cite{geng2025lamplace}, while PPAPlace learns a differentiable
timing surrogate from \emph{post-global-routing (post-GRT)} labels and optimizes placements
through that surrogate~\cite{chen2026ppaplace}.
Reinforcement-learning placers learn macro-placement policies.
Mirhoseini et al.~\cite{mirhoseini2021graph} and MaskPlace~\cite{lai2022maskplace}
train them online, ChiPFormer learns from offline
demonstrations~\cite{lai2023chipformer}, and MaskRegulate uses refinement
rewards~\cite{xue2024macroregulator}. Recent expert-guided methods add backend
feedback and expert knowledge~\cite{gao2026expertise} or learn rewards from
expert layouts~\cite{chen2026expertplacement}.
These approaches show the value of downstream awareness, but they still
optimize differentiable proxies, require expensive downstream
evaluations per design, or learn from a fixed corpus of evaluated placements.

Generative placers take a complementary path. They learn a
circuit-conditioned distribution over macro placements, because a circuit can
admit multiple geometrically distinct placements of comparable quality. ChipDiffusion demonstrates zero-shot transfer by learning from synthetic
placement coordinates~\cite{lee2024chip}. FlowPlace extends this setting
with mask-guided synthetic data and flow matching~\cite{xie2026flowplace}.
DiffPlace further conditions generation on HPWL, congestion, and overlap~\cite{trung2025diffplace},
while MacroDiff+ injects HPWL and overlap gradients during
sampling~\cite{yoon2026macrodiff}. These mechanisms improve
proxy quality and legality using training distributions shaped by placement-stage
criteria. Although diffusion models can learn from
black-box evaluations or
rewards~\cite{krishnamoorthy2023ddom,black2024ddpo,lee2026rewardscore}, this
capability has not been used to construct a graph-conditioned placement
distribution from measured downstream timing.

To close this gap, we propose \method{}, which constructs a
generative placement distribution from timing-evaluated
macro placements without external placement training data. \method{}
generates candidate macro placements and uses inexpensive placement-level
features to select a diverse subset for downstream evaluation under a fixed
budget. Each selected candidate is
evaluated with fixed macros through standard-cell placement, routing, and timing
analysis. Routed timing, wirelength, and congestion determine its Pareto-based
archive weight, while critical-net feedback guides candidates in the next iteration.
A score-based diffusion model
learns this evaluator-shaped distribution as a reusable graph-conditioned
field. At inference, the trained model generates macro placements from
Gaussian noise or refines the macro coordinates of another placer without
circuit-specific retraining.

\method{} makes three contributions.
\begin{enumerate}
\item \textbf{An evaluator-induced training distribution.} \method{} learns a graph-conditioned diffusion distribution with its probability mass determined by measured routed Pareto
relations among self-generated macro placements.

\item \textbf{A measurement-only routed archive under a fixed evaluation
budget.} Candidates are selected for evaluation with inexpensive
macro-level features and a validated acquisition procedure, while only
post-GRT measurements determine archive membership and weights.

\item \textbf{Reusable score guidance for routed objectives.} A frozen
checkpoint generates macro placements on unseen circuits or refines existing
placements, using coordinate guidance learned from the routed archive ordering.

\end{enumerate}

Among all evaluated methods, \method{} achieves the best mean post-route WNS on four of six ChiPBench designs and TNS on five. Its refinement of DREAMPlace~4.0 placements improves both
metrics on all four ICCAD2015 circuits~\cite{kim2015iccad}.

\begin{figure*}[t]
  \centering
  \includegraphics[width=\textwidth]{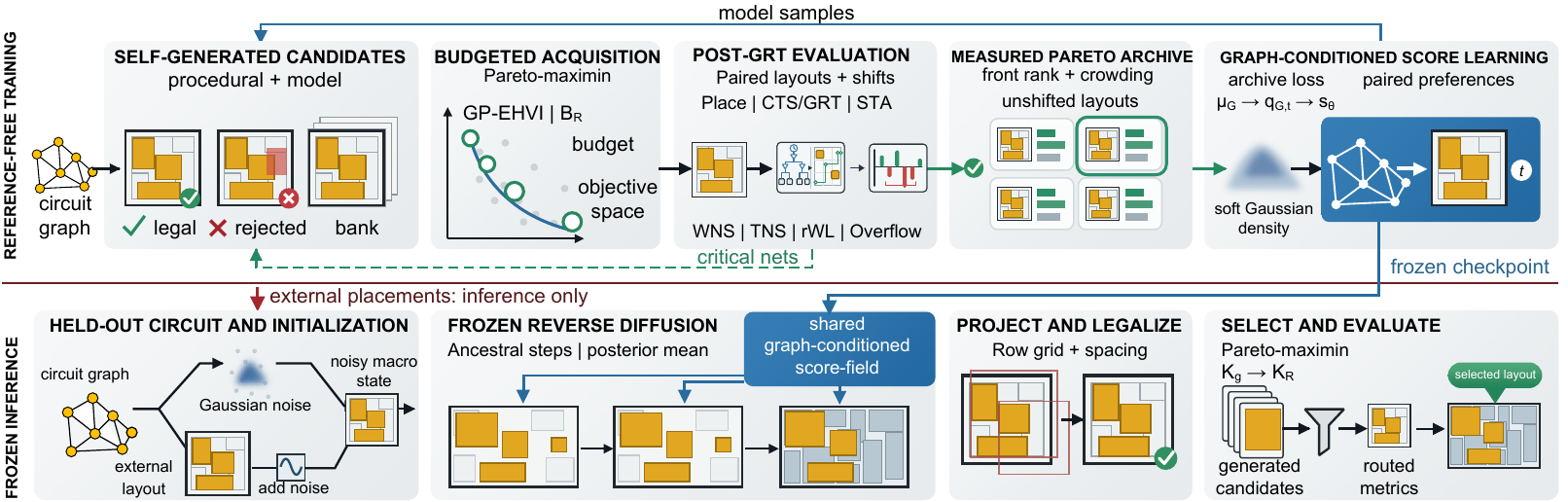}
  \caption{\method{} uses inexpensive macro features to allocate
  routed evaluations of self-generated candidates, constructs its archive from
  measured routed outcomes, and learns a score field for direct
  generation or initializer-conditioned refinement.}
  
  \label{fig:scoreplace_overview}
\end{figure*}

\section{Preliminaries}
\label{sec:preliminaries}

\subsection{Macro Placement and Evaluation Metrics}
\label{sec:prelim-placement}

A circuit netlist is modeled as a hypergraph \(G=(V,E)\). The vertices \(V\) are
macros, standard-cell clusters, or ports, and the hyperedges \(E\) are nets. Each vertex
\(i\in V\) has physical width \(w_i\) and height \(h_i\). In macro placement, the decision
variables are macro centers \(x_i=(x_i^{(1)},x_i^{(2)})\), with horizontal and vertical
coordinates, for movable macros \(i\in M\subseteq V\). Other vertices provide
fixed graph context.

The standard placement-stage wirelength proxy is HPWL. For a net \(e\), let
\(P_e(x)\) be the pin locations induced by placement \(x\), with coordinates \((p_x,p_y)\). The total HPWL is
\begin{equation}
\label{eq:hpwl}
\resizebox{0.88\columnwidth}{!}{$\displaystyle
    \operatorname{HPWL}(x)
    =
    \sum_{e\in E}
    \left(
    \max_{p\in P_e(x)} p_x-\min_{p\in P_e(x)} p_x
    +
    \max_{p\in P_e(x)} p_y-\min_{p\in P_e(x)} p_y
    \right).
$}
\end{equation}
HPWL is easy to compute and can be smoothed, making it a common objective for placement optimization.
However, a lower HPWL does not necessarily imply better post-route timing,
because routing, buffering, clocking, and standard-cell placement change
timing after macro placement~\cite{wang2025chipbench,geng2025lamplace}.

\subsection{Score-Based Diffusion Models}
\label{sec:prelim-diffusion}

For a fixed netlist \(G\), let \(x_0\) collect the \(d_G=2|M|\) coordinates of
the movable macro centers in a clean placement. During diffusion training,
we perturb these coordinates with Gaussian noise~\cite{ho2020denoising,song2020score},
\begin{equation}
\label{eq:diffusion_forward}
    x_t=\alpha_t x_0+\sigma_t\epsilon,\qquad
    \epsilon\sim\mathcal N(0,I_{d_G}).
\end{equation}
As \(t\) increases from 0 to 1, \(\alpha_t=\cos(\pi t/2)\) decreases and
\(\sigma_t=\sin(\pi t/2)\) increases, so small \(t\) leaves macros near their
original locations and \(t=1\) leaves only noise.

Given \(x_t\), \(t\), and the netlist, a denoiser \(\epsilon_\theta\) predicts
the added noise. Training minimizes the mean squared prediction error, so the
optimal prediction is the average noise consistent with these inputs.
For \(t>0\), rescaling the prediction gives an estimate of the \emph{score}
of the noisy placement density \(p_t(\cdot\mid G)\),
\begin{equation}
\label{eq:score_estimate}
    \nabla_{x_t}\log p_t(x_t\mid G)\approx
    -\epsilon_\theta(x_t,t,G)/\sigma_t .
\end{equation}
The score points toward more likely macro configurations at that noise level.
It guides successive denoising steps, starting from Gaussian noise to generate
a placement or from a partially noised layout to refine it.

\section{\method{}}
\label{sec:method}

{
Let \(\Omega_G\) denote the set of placements that keep all movable macros of
graph \(G\) inside the die without overlap. Each placement vector
\(x\in\Omega_G\) collects their horizontal and vertical center coordinates,
normalized to a die spanning \([-1,1]^2\). \method{}
pretrains its denoiser on legal layouts and then
constructs a weighted distribution over its self-generated
placements. A graph-conditioned diffusion model learns the score of the
corresponding Gaussian-smoothed density with an additional
timing preference loss. We freeze the model for generation or refinement.
Figure~\ref{fig:scoreplace_overview} summarizes the two phases.
}

\begin{center}
\begingroup
\scriptsize
\setlength{\tabcolsep}{2.2pt}
\renewcommand{\arraystretch}{0.86}
\begin{tabular}{@{}p{0.15\columnwidth}p{0.30\columnwidth}p{0.15\columnwidth}p{0.30\columnwidth}@{}}
\toprule
\multicolumn{4}{@{}l@{}}{\textbf{Key method notation}} \\
\midrule
Symbol & Meaning & Symbol & Meaning \\
\midrule
\(G,G^*\) & circuit; unseen graph & \(\mathcal D\) & training graph set \\
\(x,\Omega_G\) & placement; legal set & \(x_t\) & noisy displacement \\
\(n_G,d_G\) & node, coordinate counts & \(\Pi_G\) & row-grid projection \\
\(e_G,\psi_G\) & proxies, GP input features & \(\mathcal C_G\) & unattempted candidates \\
\(\mathcal H_G\) & feature--outcome history & \(B_R(G),b_G\) & routed budget; used \\
\(W_R\) & parallel routed calls & \(\mathcal A_G^R,N_G\) & routed archive; size \\
\(\Phi_G^R,z^R\) & measurement; objectives & \(\mathcal P_G^R\) & critical-path nets \\
\(F_i,\widetilde C_i\) & front rank; crowding & \(\bar w_i\) & archive weight of \(i\) \\
\(h_G,p_{\rm drop}\) & path condition; dropout & \(\mu_G,q_{G,t}\) & archive law, noisy density \\
\(s_G^*\) & score of \(q_{G,t}\) & \(\alpha_t,\sigma_t\) & signal and noise scales \\
\(\epsilon,\theta\) & noise; denoiser weights & \(\epsilon_\theta,\mathcal L(\theta)\) & denoiser; training loss \\
\(K_g,K_R\) & attempt, evaluation caps & \(t_s\) & refinement start level \\
\bottomrule
\end{tabular}
\endgroup
\end{center}

\subsection{Constructing the Routed-Feedback Archive}
\label{sec:method-target}

{
For geometry pretraining, we draw legal starts \(b\),
placing large macros first and favoring boundary sites. We move or
swap macros to form eight variants and repeat from the best layout.
Using estimated standard-cell cluster locations, we weight relative
reductions in HPWL, mean routing demand in the busiest 10\% of
bins, and density overflow by \(0.5\), \(0.3\), and \(0.2\), respectively.
We retain the best feasible variant or \(b\) if none improves on it.

Post-GRT is the least expensive stage that stays well aligned with final routed outcomes~\cite{chen2026ppaplace}.
\method{} builds \(\mathcal A_G^R\) iteratively.
Each iteration draws model samples
from new legal starts using independent noise.
Each candidate is described by path-weighted HPWL
\(E_{\mathrm{path}}\), macro HPWL \(E_{\mathrm{macroWL}}\),
and density \(E_{\mathrm{density}}\), denoted as
\(e_G(x)=(E_{\mathrm{path}},E_{\mathrm{macroWL}},E_{\mathrm{density}})\).
Adding two geometric features, the fraction of macros near the die
boundary and the maximum bin utilization, extends \(e_G(x)\) to the
five-feature input vector \(\psi_G(x)\). A candidate bank \(\mathcal C_G\) retains distinct, unattempted geometry-feasible candidates for later iterations.

We select two candidates generated from the same start. Pareto-maximin prioritizes
nondominated candidates and maximizes their minimum distance to selected or evaluated placements in normalized \(e_G\)-space. With no history, it starts nearest the
ideal point. For each selected candidate \(u_i\), we record
\((\psi_G(u_i),z^R(x_i))\) in \(\mathcal H_G\), where
\(x_i=\Pi_G(u_i)\).
Once sufficient feature--outcome pairs are available, a \emph{Gaussian process (GP)} models each routed
objective. Leave-one-out validation compares the refitted GP models with a
constant predictor in normalized squared error, and GP-guided selection is
enabled only when the mean error reduction passes a one-sided test at the
nominal 5\% significance level. Accepted models guide selection through \emph{expected hypervolume improvement (EHVI)} with deterministic Sobol sampling. Otherwise, Pareto-maximin continues.

The deterministic operator \(\Pi_G\) aligns macro coordinates with the
legal row grid within the core and resolves recoverable overlaps while enforcing macro spacing. Only legal
placements proceed to evaluation. Their macros remain fixed while
standard cells are placed and legalized, followed by CTS, GRT,
routed-parasitic estimation, and STA. We repeat each run
after shifting all macros one site to the right. Each pair uses four
calls, with up to \(W_R\) in parallel. Every dispatched run counts toward \(B_R(G)\).
Each successful evaluation returns the measurements \(\Phi_G^R\)
and the objectives \(z^R\) to minimize
}
\begin{equation}
\label{eq:routed_record}
{
\begin{aligned}
\Phi_G^R(x_i)&=(\mathrm{WNS}_R,\mathrm{TNS}_R,\mathrm{rWL},
\mathrm{Ovfl}_R,\mathcal P_G^R),\\
z^R(x_i)&=(-\mathrm{WNS}_R,-\mathrm{TNS}_R,
\mathrm{rWL},\mathrm{Ovfl}_R).
\end{aligned}
}
\end{equation}
{
\begin{wrapfigure}[8]{r}{0.5\columnwidth}
\vspace{-14pt}
\centering
\includegraphics[width=\linewidth]{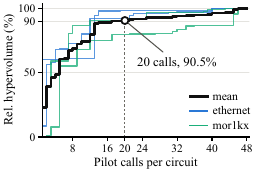}\par
\vspace{-10pt}
\caption{Pilot RelHV.}
\label{fig:budget_saturation}
\vspace{-9pt}
\end{wrapfigure}%
Here \(\mathrm{Ovfl}_R\) is GRT overflow and \(\mathcal P_G^R\)
contains data nets on the worst path to each violating endpoint.
The shifts test whether the timing order persists.
Valid unshifted metrics from~\eqref{eq:routed_record}
update the acquisition history \(\mathcal H_G\). Records with mapped critical
nets also enter \(\mathcal A_G^R\) as \((x_i,z^R(x_i),\mathcal P_G^R)\) and
supply spatial path feedback for proposal and score learning.

In a pilot on \texttt{ethernet} and \texttt{mor1kx} with two seeds per
circuit, we evaluate each layout once. We measure the \emph{hypervolume
(HV)} dominated by the archive's Pareto front, with normalization and
reference points fixed per circuit. Let \(\mathcal A_b\) contain the
valid records from the first \(b\) dispatched calls. We define
\emph{relative hypervolume (RelHV)} as
\(\operatorname{RelHV}(b)=\operatorname{HV}(\mathcal A_b)/
\operatorname{HV}(\mathcal A_{48})\).
Across the four traces, mean RelHV rises from 88.9\% at 16 calls to
90.5\% at 20 and 91.6\% at 24 (Fig.~\ref{fig:budget_saturation}).
At 20 calls, the individual values range from 79.7\% to 98.2\%.

In training, we evaluate 20 candidates per circuit, one pair from
a common start in each of ten rounds. Even when neither candidate
increases HV, their timing difference can reveal a stable preference.
Repeating each evaluation after a one-site shift tests this stability
and brings the budget to \(B_R=40\) calls per circuit.

To turn the resulting archive into a training distribution, \method{}
assigns greater weight to better Pareto fronts and less crowded regions.
Each objective is normalized by subtracting its 10th percentile and
dividing by its 10th-to-90th percentile span, with a positive lower bound
on the denominator. Negative values are clipped to zero.
Nondominated sorting~\cite{deb2002nsga2} assigns each record \(i\) a
zero-based front rank \(F_i\), while a bounded crowding score \(C_i\)
measures sparsity within its front.
For a nonempty archive with \(N_G=|\mathcal A_G^R|\) records, we normalize
crowding as \(\widetilde C_i=C_i/\max_j C_j\), setting
\(\widetilde C_i=0\) when all crowding scores are zero.
The normalized training weight of record \(i\) is
}
\begin{equation}
\label{eq:archive_weights}
{
\bar w_i=
\frac{e^{-F_i}(1+\widetilde C_i)}
{\sum_{j=1}^{N_G}e^{-F_j}(1+\widetilde C_j)},
\qquad i=1,\ldots,N_G.
}
\end{equation}
{
To guide candidate generation, we aggregate critical-net feedback from first-front records using crowding weights and map it to compact pins. The normalized, clipped weights enter the proposal objective, while each denoiser node receives its maximum incident-pin weight. These node features and global path statistics form \(h_G\). Training omits path feedback with probability \(p_{\rm drop}\).
The resulting condition \(\widetilde h_G\) is zero when omitted and \(h_G\) otherwise.
}

\subsection{Evaluator-Induced Score Learning}
\label{sec:method-score}

For diffusion, \(x_i\) denotes the displacement from the
legal start \(b_i\) to the recorded placement, divided by \(0.2\).
The archive distribution \(\mu_G\) assigns probability \(\bar w_i\) to record \(i\).
Adding Gaussian noise as in~\eqref{eq:diffusion_forward} gives the marginal density
\begin{equation}
\label{eq:archive_noised_marginal}
    q_{G,t}(x_t)
    =
    \sum_{i=1}^{N_G}\bar w_i\,
    \mathcal N\!\left(x_t;\alpha_t x_i,\sigma_t^2 I_{d_G}\right),
    \quad \sigma_t>0.
\end{equation}
The resulting mixture has score
\begin{equation}
\label{eq:archive_score}
    s_G^*(x_t,t)
    =
    \nabla_{x_t}\log q_{G,t}(x_t),
    \qquad 0<t\leq1.
\end{equation}
{
We encode \(b_i\) in \(G\). Conditioning on a start restricts
\eqref{eq:archive_noised_marginal} to its records and renormalizes their weights.
}

Training uses archive-weighted denoising score matching. We sample a training
graph \(G\) uniformly, then a record \(i\) uniformly from its archive.
Independent draws of \(t\sim\mathcal U(0,1)\), Gaussian noise,
and dropout complete the sampling. The archive loss is
\begin{equation}
\label{eq:archive_weighted_dsm}
{
    \mathcal L(\theta)
    =
    \mathbb E
    \left[
    \frac{N_G\bar w_i}{2n_G}
    \left\|
    \epsilon
    -
    \epsilon_\theta(\alpha_t x_i+\sigma_t\epsilon,t,G,\widetilde h_G)
    \right\|_2^{2}
    \right].
}
\end{equation}
{
Here \(n_G=|V|\). The factor \(N_G\bar w_i\) corrects uniform
record sampling to recover the archive weights.
}

We parameterize the noise estimate as
\(\epsilon_\theta=\sigma_t x_t+\alpha_t v_\theta\).
Geometry pretraining minimizes the mean squared error between \(v_\theta\)
and the target velocity \(\alpha_t\epsilon-\sigma_t x_i\).

Placements on the same Pareto front can differ in timing.
For \(m\in\{\mathrm{WNS},\mathrm{TNS}\}\), we compare the ranges
of the original and shifted readings for placements \(A\) and \(B\). Overlap
gives \(r_m=0\). Otherwise, \(r_m\) is the gap divided by the
span of all four readings, positive if \(A\) is better and negative
otherwise. We set \(u=(r_{\rm WNS}+2r_{\rm TNS})/3\), or
\(u=0\) for conflicting votes or incomplete pairs.

Let \(\Delta_\theta\) be the mean squared velocity error for \(B\)
minus that for \(A\), using the same \(t\) and noise for both.
Let \(\mathcal P\) collect pairs with \(u\ne0\) in the current round.
We freeze a copy \(\theta^-\) at the start of the round and minimize
\[
 \mathcal L(\theta)+\mathbb E_{(A,B,u)\in\mathcal P}
 \bigl[|u|\log(1+e^{-2\,\mathrm{sgn}(u)(\Delta_\theta-\Delta_{\theta^-})})\bigr].
\]
The second term decreases as the error gap in favor of the better
layout grows relative to the frozen model. If \(\mathcal P\) is empty, we
use~\eqref{eq:archive_weighted_dsm} alone.

The denoiser \(\epsilon_\theta\) predicts noise for movable macro coordinates
using an attention-based graph neural network.
Its node features contain physical sizes, noisy displacements and fixed context
coordinates, macro indicators, diffusion time, a graph-level design token,
and aligned path criticality.

\subsection{Training Loop and Inference Modes}
\label{sec:method-training}

{
Algorithm~\ref{alg:scoreplace} trains all layers.
Algorithm~\ref{alg:scoreplace-inference} applies the frozen model to unseen circuits.
Generation uses a fresh legal start \(b\), while refinement
uses \(b=\Pi_{G^*}(x^{\rm init})\). The operator \(R_G\) enforces
macro bounds and reduces overlaps on \(b+0.2x_t\), then converts back
to displacements.
}
\begin{algorithm}[ht]
\caption{\method{} Training}
\label{alg:scoreplace}
\footnotesize
\setlength{\baselineskip}{8.7pt}
\begin{algorithmic}[1]
\REQUIRE Training graphs \(\mathcal D\), routed budgets \(\{B_R(G)\}\), parallel capacity \(W_R\)
\STATE Randomly initialize \(\epsilon_\theta\) and, for each \(G\), set \(\mathcal A_G^R,\mathcal H_G,\mathcal C_G\leftarrow\emptyset\), \(b_G\leftarrow0\), and \(h_G\leftarrow0\)
\STATE Pretrain \(\theta\) on self-generated geometric targets
\WHILE{some \(G\) has at least four calls left}
    \STATE Fix \(\theta^-\leftarrow\theta\) and reset the pair set \(\mathcal P\)
    \FOR{\(G\in\mathcal D\) with \(b_G+4\leq B_R(G)\)}
        \STATE \(\mathcal C_G\leftarrow\mathcal C_G\cup\operatorname{ScreenValid}(\operatorname{Propose}(G,\epsilon_\theta,h_G))\)
        \STATE Acquire a pair from \(\mathcal C_G\) using \(\mathcal H_G\), mark it attempted and project both candidates with \(\Pi_G\)
        \STATE Evaluate the pair and its shifts, count calls in \(b_G\) and update \(\mathcal H_G\) from valid unshifted runs
        \STATE For projected layouts \(A,B\), add \((A,B,u)\) to \(\mathcal P\) if \(u\ne0\)
        \STATE Archive valid unshifted records in \(\mathcal A_G^R\). On new records, update \(\bar w_i\) using~\eqref{eq:archive_weights} and \(h_G\leftarrow\operatorname{PathAgg}(\operatorname{Front}_0(\mathcal A_G^R))\)
    \ENDFOR
    \STATE Abort on persistent empty feedback
    \STATE On new records, \(\theta\leftarrow\operatorname{ScoreTrain}(\theta,\theta^-,\{\mathcal A_G^R\},\{h_G\},\mathcal P)\)
\ENDWHILE
\ENSURE Frozen \(\epsilon_\theta\) and routed archives \(\{\mathcal A_G^R\}\)
\end{algorithmic}
\end{algorithm}

\begin{algorithm}[htbp]
\caption{\method{} Inference}
\label{alg:scoreplace-inference}
\footnotesize
\setlength{\baselineskip}{8.7pt}
\begin{algorithmic}[1]
\REQUIRE Unseen graph \(G^*\), frozen \(\epsilon_\theta\), mode \(d\in\{\textsc{Generate},\textsc{Refine}\}\), budgets \(K_g,K_R\), optional \(x^{\mathrm{init}}\), level \(t_s\)
\STATE Keep \(\theta\) fixed, set \(t_{\min}=10^{-4}\), and clip \(t_s\) to \([t_{\min},0.999]\)
\STATE Build fixed graph context with \(h_{G^*}=0\) and set \(\mathcal C^*\leftarrow\emptyset\)
\FOR{\(k=1,\ldots,K_g\)}
    \IF{\(d=\textsc{Generate}\)}
        \STATE Draw \(b\). Set \(t_k\leftarrow1-t_{\min}\) and draw \(x_{t_k}^{(k)}\sim\mathcal N(0,I_{d_{G^*}})\)
    \ELSE
        \STATE Set \(b\leftarrow\Pi_{G^*}(x^{\mathrm{init}})\), draw \(\epsilon^{(k)}\sim\mathcal N(0,I_{d_{G^*}})\), and set \(t_k\leftarrow t_s\), \(x_{t_k}^{(k)}\leftarrow\alpha_{t_s}(x^{\mathrm{init}}-b)/0.2+\sigma_{t_s}\epsilon^{(k)}\)
    \ENDIF
    \STATE Attach \(b\) to \(G^*\) and set \(x_{t_k}^{(k)}\leftarrow R_{G^*}(x_{t_k}^{(k)})\)
    \FOR{successive time levels \(t>t^-\geq t_{\min}\), starting at \(t_k\)}
        \STATE Draw \(z_t\sim\mathcal N(0,I_{d_{G^*}})\) at nonterminal \textsc{Generate} steps, otherwise set \(z_t=0\)
        \STATE \(\widehat\epsilon_t\leftarrow\epsilon_\theta(x_t^{(k)},t,G^*,0)\)
        \STATE \(x_{t^-}^{(k)}\leftarrow R_{G^*}\!\left(\operatorname{ReverseStep}(x_t^{(k)},\widehat\epsilon_t,t,t^-,z_t)\right)\)
    \ENDFOR
    \STATE Add \(\operatorname{LegalizeValid}_{G^*}(b+0.2x_{t_{\min}}^{(k)})\) to \(\mathcal C^*\)
\ENDFOR
\STATE \(\mathcal S\leftarrow\operatorname{ProjectValid}_{G^*}(\operatorname{ParetoMaximin}(\mathcal C^*,\min\{K_R,|\mathcal C^*|\}))\), using \(\Pi_{G^*}\), and evaluate \(\mathcal S\) with fixed macros
\ENSURE Metrics for \(\mathcal S\), with final selection as in Section~\ref{sec:experimental-setup} and frozen model and archive
\end{algorithmic}
\end{algorithm}

\section{Experiments and Results}
\label{sec:experiments}

\begin{table*}[!t]
\centering
\setlength{\abovecaptionskip}{1pt}
\caption{Held-out ChiPBench post-route results under OpenROAD.
rWL is routed wirelength in $10^6\,\mu\mathrm{m}$ ($1\,\mathrm{m}$), Cong. is congestion.
Entries are three-seed means with standard deviations.
\ranklegend}
\label{tab:chipbench}
\scriptsize
\renewcommand{\arraystretch}{0.80}
\setlength{\tabcolsep}{1.6pt}
\resizebox{\textwidth}{!}{%
\begin{tabular}{@{}ll*{8}{c}@{}}
\toprule
& & \multicolumn{3}{c}{Prior placers} &
\multicolumn{3}{c}{Generative placers} &
\multicolumn{2}{c}{\method{}} \\
\cmidrule(lr){3-5}\cmidrule(lr){6-8}\cmidrule(lr){9-10}
Design & Metric & DREAMPlace~4.0~\cite{liao2023dreamplace4} &
MaskPlace~\cite{lai2022maskplace} & AutoDMP~\cite{agnesina2023autodmp} &
ChipDiffusion~\cite{lee2024chip} & DiffPlace~\cite{trung2025diffplace} &
FlowPlace~\cite{xie2026flowplace} & Direct & DREAMPlace~4.0$\rightarrow$\method{} \\
\midrule
\multirow{4}{*}{Ariane-133} & rWL$\downarrow$ & \ms{7.05}{.22} & \ms{7.64}{.23} & \secondbest{\ms{6.30}{.18}} & \ms{7.12}{.27} & \ms{7.19}{.14} & \best{\ms{6.26}{.11}} & \ms{6.65}{.16} & \ms{6.45}{.13} \\
& Cong.$\downarrow$ & \ms{.264}{.018} & \ms{.269}{.010} & \secondbest{\ms{.218}{.012}} & \ms{.260}{.010} & \ms{.238}{.012} & \best{\ms{.212}{.012}} & \ms{.246}{.011} & \ms{.232}{.005} \\
& TNS$\uparrow$ & \ms{-584.1}{171.5} & \ms{-570.6}{229.1} & \ms{-148.7}{45.6} & \ms{-479.8}{118.9} & \ms{-406.3}{96.7} & \ms{-256.0}{71.3} & \secondbest{\ms{-84.7}{20.9}} & \best{\ms{-78.5}{9.0}} \\
& WNS$\uparrow$ & \ms{-.73}{.06} & \ms{-.51}{.09} & \ms{-.41}{.03} & \ms{-.60}{.07} & \ms{-.58}{.04} & \ms{-.51}{.03} & \secondbest{\ms{-.36}{.02}} & \best{\ms{-.33}{.01}} \\
\cmidrule(lr){1-10}
\multirow{4}{*}{Ariane-136} & rWL$\downarrow$ & \secondbest{\ms{7.04}{.14}} & \ms{8.65}{.25} & \ms{7.19}{.15} & \ms{7.15}{.14} & \ms{7.29}{.10} & \ms{7.38}{.10} & \ms{7.51}{.14} & \best{\ms{6.75}{.18}} \\
& Cong.$\downarrow$ & \secondbest{\ms{.254}{.005}} & \ms{.296}{.014} & \ms{.276}{.009} & \ms{.271}{.013} & \best{\ms{.245}{.006}} & \ms{.278}{.009} & \ms{.264}{.008} & \ms{.293}{.007} \\
& TNS$\uparrow$ & \ms{-166.4}{30.7} & \ms{-465.1}{89.4} & \ms{-126.5}{16.0} & \ms{-304.8}{74.3} & \ms{-260.2}{52.9} & \ms{-171.4}{49.9} & \secondbest{\ms{-95.8}{20.8}} & \best{\ms{-72.8}{9.1}} \\
& WNS$\uparrow$ & \ms{-1.34}{.13} & \ms{-1.50}{.17} & \ms{-1.01}{.07} & \ms{-1.33}{.14} & \ms{-1.36}{.09} & \ms{-1.28}{.05} & \secondbest{\ms{-.93}{.08}} & \best{\ms{-.80}{.04}} \\
\midrule
\multirow{4}{*}{BP} & rWL$\downarrow$ & \ms{9.19}{.19} & \ms{10.30}{.28} & \ms{9.61}{.18} & \ms{9.68}{.48} & \ms{10.38}{.20} & \ms{9.25}{.43} & \best{\ms{8.87}{.20}} & \secondbest{\ms{8.93}{.24}} \\
& Cong.$\downarrow$ & \ms{.423}{.011} & \ms{.449}{.048} & \ms{.419}{.011} & \ms{.448}{.014} & \ms{.451}{.016} & \best{\ms{.384}{.018}} & \ms{.404}{.019} & \secondbest{\ms{.396}{.013}} \\
& TNS$\uparrow$ & \ms{-155.1}{22.2} & \ms{-801.2}{151.0} & \ms{-159.0}{27.4} & \ms{-716.6}{178.7} & \ms{-175.3}{32.8} & \ms{-135.0}{30.2} & \secondbest{\ms{-118.1}{23.0}} & \best{\ms{-104.2}{17.4}} \\
& WNS$\uparrow$ & \ms{-2.10}{.20} & \ms{-2.34}{.20} & \ms{-1.59}{.17} & \ms{-1.99}{.23} & \ms{-2.15}{.26} & \ms{-1.71}{.15} & \secondbest{\ms{-1.46}{.12}} & \best{\ms{-1.38}{.12}} \\
\cmidrule(lr){1-10}
\multirow{4}{*}{BP-BE} & rWL$\downarrow$ & \ms{3.88}{.13} & \ms{3.85}{.11} & \ms{4.15}{.04} & \ms{4.56}{.12} & \ms{4.33}{.16} & \secondbest{\ms{3.77}{.11}} & \ms{3.79}{.05} & \best{\ms{3.62}{.04}} \\
& Cong.$\downarrow$ & \best{\ms{.521}{.015}} & \ms{.532}{.029} & \ms{.628}{.021} & \ms{.619}{.014} & \ms{.595}{.024} & \ms{.538}{.019} & \ms{.539}{.029} & \secondbest{\ms{.523}{.022}} \\
& TNS$\uparrow$ & \ms{-52.0}{9.0} & \ms{-55.7}{18.1} & \ms{-56.0}{13.8} & \ms{-73.0}{13.0} & \ms{-56.8}{14.1} & \ms{-41.0}{5.9} & \secondbest{\ms{-32.8}{8.6}} & \best{\ms{-24.3}{5.1}} \\
& WNS$\uparrow$ & \ms{-1.97}{.14} & \ms{-1.79}{.20} & \ms{-2.23}{.06} & \ms{-2.06}{.13} & \ms{-2.20}{.25} & \ms{-1.82}{.13} & \secondbest{\ms{-1.75}{.13}} & \best{\ms{-1.62}{.06}} \\
\cmidrule(lr){1-10}
\multirow{4}{*}{BP-FE} & rWL$\downarrow$ & \ms{3.09}{.05} & \secondbest{\ms{2.99}{.08}} & \ms{3.52}{.09} & \ms{3.24}{.10} & \ms{3.04}{.10} & \ms{3.11}{.06} & \best{\ms{2.69}{.08}} & \ms{3.01}{.08} \\
& Cong.$\downarrow$ & \ms{.545}{.010} & \best{\ms{.452}{.026}} & \ms{.683}{.028} & \ms{.560}{.021} & \ms{.568}{.030} & \ms{.564}{.024} & \secondbest{\ms{.497}{.021}} & \ms{.596}{.018} \\
& TNS$\uparrow$ & \ms{-30.4}{5.1} & \ms{-7.2}{1.6} & \best{\ms{-2.9}{.7}} & \ms{-61.2}{12.0} & \ms{-22.8}{5.3} & \ms{-33.9}{7.0} & \ms{-4.9}{1.2} & \secondbest{\ms{-4.1}{.8}} \\
& WNS$\uparrow$ & \ms{-.89}{.04} & \ms{-.57}{.08} & \best{\ms{-.34}{.02}} & \ms{-1.10}{.07} & \ms{-1.08}{.12} & \ms{-1.00}{.07} & \secondbest{\ms{-.41}{.02}} & \ms{-.43}{.04} \\
\midrule
\multirow{4}{*}{SweRV Wrapper} & rWL$\downarrow$ & \ms{5.01}{.05} & \ms{5.06}{.18} & \secondbest{\ms{4.50}{.07}} & \ms{5.14}{.11} & \ms{5.23}{.20} & \best{\ms{4.45}{.06}} & \ms{4.60}{.07} & \best{\ms{4.45}{.12}} \\
& Cong.$\downarrow$ & \ms{.408}{.007} & \ms{.414}{.024} & \best{\ms{.349}{.017}} & \ms{.412}{.014} & \ms{.385}{.015} & \secondbest{\ms{.358}{.013}} & \ms{.381}{.013} & \ms{.372}{.015} \\
& TNS$\uparrow$ & \ms{-511.1}{58.6} & \ms{-698.7}{253.3} & \ms{-721.1}{80.6} & \ms{-596.0}{186.7} & \ms{-509.1}{65.5} & \ms{-507.8}{77.0} & \secondbest{\ms{-364.2}{64.5}} & \best{\ms{-326.4}{48.7}} \\
& WNS$\uparrow$ & \ms{-1.07}{.07} & \ms{-1.16}{.22} & \ms{-1.07}{.09} & \ms{-1.14}{.10} & \ms{-1.20}{.07} & \best{\ms{-.87}{.04}} & \ms{-1.03}{.06} & \secondbest{\ms{-.99}{.04}} \\
\bottomrule
\end{tabular}
}
\end{table*}

\newcommand{\deferrediccadtable}{%
\begin{table*}[!t]
\centering
\resulttablecaption
\caption{ICCAD2015 OpenROAD post-route results with frozen ChiPBench-trained \method{} models.
WNS in \(10^3\,\mathrm{ps}\) and TNS in \(10^6\,\mathrm{ps}\).
\ranklegend}
\label{tab:iccad}
\footnotesize
\let\ms\tablems
\renewcommand{\arraystretch}{1.0}
\setlength{\tabcolsep}{1pt}
\resizebox{\textwidth}{!}{%
\begin{tabular}{@{}llccc*{5}{cc}@{}}
\toprule
& & \multicolumn{3}{c}{Non-generative baselines} &
\multicolumn{10}{c}{Generative methods and refinement} \\
\cmidrule(lr){3-5}\cmidrule(lr){6-15}
Design & Metric & DP4~\cite{liao2023dreamplace4} &
LP~\cite{geng2025lamplace} & MP~\cite{lai2022maskplace} &
\multicolumn{2}{c}{CD~\cite{lee2024chip}} &
\multicolumn{2}{c}{DF~\cite{trung2025diffplace}} &
\multicolumn{2}{c}{FP~\cite{xie2026flowplace}} &
\multicolumn{2}{c}{SP} &
\multicolumn{2}{c}{DP4$\rightarrow$SP} \\
\cmidrule(lr){6-7}\cmidrule(lr){8-9}\cmidrule(lr){10-11}\cmidrule(lr){12-13}\cmidrule(lr){14-15}
& & & & & \(K{=}1\) & \(K{=}16\) & \(K{=}1\) & \(K{=}16\) & \(K{=}1\) & \(K{=}16\) & \(K{=}1\) & \(K{=}16\) & \(K{=}1\) & \(K{=}16\) \\
\midrule
\multirow{4}{*}{Superblue7} & rWL$\downarrow$ &
\ms{182.50}{5.58} & \ms{168.00}{5.86} & \ms{174.98}{5.46} &
\ms{165.42}{6.24} & \ms{164.35}{8.13} & \ms{171.36}{7.48} & \ms{172.27}{7.98} &
\ms{152.22}{3.87} & \secondbest{\ms{152.13}{2.93}} & \ms{156.86}{3.21} & \ms{153.50}{2.92} &
\ms{176.86}{4.31} & \best{\ms{149.61}{3.26}} \\
 & Cong.$\downarrow$ &
\ms{5.701}{1.326} & \ms{.757}{.243} & \ms{3.034}{.862} &
\ms{2.035}{.476} & \ms{1.814}{.501} & \ms{1.971}{.344} & \ms{1.938}{.301} &
\secondbest{\ms{.077}{.022}} & \best{\ms{.068}{.013}} & \ms{.411}{.151} & \ms{.096}{.028} &
\ms{.470}{.134} & \ms{.080}{.020} \\
 & TNS$\uparrow$ &
\ms{-153.11}{37.12} & \best{\ms{-93.30}{15.98}} & \ms{-286.40}{75.77} &
\ms{-222.51}{66.07} & \ms{-163.27}{43.65} & \ms{-211.51}{47.05} & \ms{-186.76}{58.78} &
\ms{-224.44}{62.92} & \ms{-192.18}{40.66} & \ms{-158.53}{59.10} & \ms{-113.01}{23.90} &
\ms{-152.02}{36.78} & \secondbest{\ms{-106.28}{26.14}} \\
 & WNS$\uparrow$ &
\ms{-65.35}{11.74} & \best{\ms{-46.20}{4.74}} & \ms{-93.06}{10.28} &
\ms{-63.57}{8.04} & \ms{-56.51}{5.67} & \ms{-70.34}{4.67} & \ms{-67.61}{4.94} &
\ms{-89.91}{11.85} & \ms{-83.30}{10.17} & \ms{-75.15}{11.50} & \secondbest{\ms{-52.90}{5.82}} &
\ms{-75.48}{9.17} & \ms{-53.33}{5.27} \\
\cmidrule(lr){1-15}
\multirow{4}{*}{Superblue10} & rWL$\downarrow$ &
\ms{210.14}{9.25} & \ms{189.83}{5.69} & \ms{180.63}{8.23} &
\ms{187.22}{6.55} & \ms{185.59}{8.08} & \ms{182.91}{5.67} & \ms{185.48}{6.25} &
\ms{197.67}{10.24} & \ms{196.53}{6.81} & \secondbest{\ms{179.96}{4.51}} & \ms{180.00}{5.38} &
\ms{203.60}{4.10} & \best{\ms{178.02}{3.27}} \\
 & Cong.$\downarrow$ &
\ms{3.238}{1.285} & \ms{.235}{.059} & \ms{.625}{.189} &
\ms{.457}{.160} & \ms{.374}{.101} & \ms{.644}{.121} & \ms{.637}{.097} &
\ms{.164}{.040} & \ms{.145}{.033} & \ms{.260}{.034} & \secondbest{\ms{.138}{.025}} &
\ms{.311}{.086} & \best{\ms{.113}{.022}} \\
 & TNS$\uparrow$ &
\ms{-423.70}{123.27} & \ms{-267.52}{46.73} & \ms{-351.15}{64.13} &
\ms{-369.05}{92.33} & \ms{-287.79}{55.74} & \ms{-320.63}{69.85} & \ms{-267.48}{71.48} &
\ms{-440.05}{85.60} & \ms{-357.65}{61.98} & \ms{-182.16}{40.97} & \secondbest{\ms{-146.36}{25.23}} &
\ms{-176.52}{61.66} & \best{\ms{-137.16}{27.47}} \\
 & WNS$\uparrow$ &
\ms{-188.52}{29.48} & \ms{-72.38}{6.58} & \ms{-68.84}{6.03} &
\ms{-75.59}{6.56} & \ms{-70.09}{6.21} & \ms{-77.24}{7.33} & \ms{-69.37}{7.42} &
\ms{-86.68}{6.25} & \ms{-84.86}{5.91} & \ms{-54.39}{3.82} & \ms{-53.70}{3.53} &
\secondbest{\ms{-52.04}{4.21}} & \best{\ms{-48.48}{3.03}} \\
\cmidrule(lr){1-15}
\multirow{4}{*}{Superblue16} & rWL$\downarrow$ &
\ms{113.66}{3.89} & \ms{99.75}{4.66} & \ms{96.90}{3.68} &
\ms{102.82}{2.18} & \ms{103.14}{1.91} & \ms{99.91}{4.88} & \ms{100.46}{4.54} &
\secondbest{\ms{92.43}{3.20}} & \best{\ms{92.09}{5.24}} & \ms{96.60}{3.02} & \ms{96.37}{3.97} &
\ms{107.29}{3.15} & \ms{94.48}{2.63} \\
 & Cong.$\downarrow$ &
\ms{13.090}{5.243} & \ms{1.097}{.268} & \ms{7.620}{1.781} &
\ms{11.127}{3.650} & \ms{9.542}{3.661} & \ms{4.653}{1.004} & \ms{4.216}{.838} &
\ms{.625}{.225} & \secondbest{\ms{.580}{.204}} & \ms{1.048}{.209} & \ms{.990}{.176} &
\ms{1.313}{.272} & \best{\ms{.512}{.085}} \\
 & TNS$\uparrow$ &
\ms{-241.47}{98.38} & \ms{-144.98}{25.96} & \ms{-268.10}{69.02} &
\ms{-288.57}{80.84} & \ms{-227.62}{66.92} & \ms{-231.43}{48.71} & \ms{-195.39}{44.05} &
\ms{-244.84}{100.39} & \ms{-173.79}{49.00} & \ms{-115.42}{41.78} & \secondbest{\ms{-90.89}{26.10}} &
\ms{-100.84}{22.08} & \best{\ms{-81.15}{11.62}} \\
 & WNS$\uparrow$ &
\ms{-68.61}{9.63} & \ms{-41.69}{5.92} & \ms{-54.22}{4.22} &
\ms{-61.08}{8.40} & \ms{-53.72}{8.16} & \ms{-54.12}{8.05} & \ms{-48.75}{6.83} &
\ms{-46.11}{7.82} & \ms{-41.42}{5.78} & \ms{-34.64}{5.69} & \ms{-31.52}{3.40} &
\secondbest{\ms{-30.64}{2.04}} & \best{\ms{-29.60}{1.52}} \\
\cmidrule(lr){1-15}
\multirow{4}{*}{Superblue18} & rWL$\downarrow$ &
\best{\ms{44.21}{1.83}} & \ms{48.34}{3.22} & \ms{54.95}{2.27} &
\ms{56.82}{3.06} & \ms{56.89}{3.02} & \ms{52.70}{2.47} & \ms{53.03}{2.25} &
\ms{53.07}{1.92} & \ms{53.70}{3.02} & \ms{47.95}{1.22} & \ms{46.79}{1.53} &
\ms{45.86}{1.31} & \secondbest{\ms{44.31}{1.07}} \\
 & Cong.$\downarrow$ &
\ms{.195}{.066} & \ms{.040}{.007} & \ms{.576}{.175} &
\ms{1.407}{.323} & \ms{1.353}{.222} & \ms{.454}{.122} & \ms{.397}{.084} &
\ms{.030}{.005} & \secondbest{\ms{.029}{.004}} & \ms{.048}{.015} & \ms{.038}{.016} &
\ms{.074}{.029} & \best{\ms{.023}{.008}} \\
 & TNS$\uparrow$ &
\ms{-24.10}{6.57} & \ms{-21.17}{3.94} & \ms{-113.82}{30.07} &
\ms{-68.62}{14.71} & \ms{-60.64}{11.70} & \ms{-59.21}{13.09} & \ms{-40.15}{9.02} &
\ms{-56.02}{8.15} & \ms{-50.14}{7.93} & \ms{-13.71}{2.53} & \ms{-12.17}{2.51} &
\secondbest{\ms{-11.91}{2.13}} & \best{\ms{-10.12}{1.76}} \\
 & WNS$\uparrow$ &
\ms{-33.11}{2.33} & \ms{-30.82}{3.85} & \ms{-37.40}{3.42} &
\ms{-39.09}{4.19} & \ms{-38.21}{3.52} & \ms{-35.16}{5.24} & \ms{-29.16}{3.23} &
\ms{-35.32}{2.14} & \ms{-34.70}{2.23} & \ms{-23.97}{3.21} & \secondbest{\ms{-21.40}{2.92}} &
\ms{-21.47}{1.86} & \best{\ms{-20.71}{1.13}} \\
\bottomrule
\end{tabular}}
\end{table*}
}

\newcommand{\deferredmechanismtable}{%
\begin{table}[ht]
\centering
\resulttablecaption
\caption{OpenROAD post-route ablations on Superblue16. WNS in \(10^3\,\mathrm{ps}\), TNS in \(10^6\,\mathrm{ps}\).
\ranklegend}
\label{tab:mechanism}
\scriptsize
\renewcommand{\arraystretch}{0.84}
\setlength{\tabcolsep}{1.8pt}
\resizebox{\columnwidth}{!}{%
\begin{tabular}{@{}lrrrr@{}}
\toprule
Method & WNS$\uparrow$ & TNS$\uparrow$ & rWL$\downarrow$ & Cong.$\downarrow$ \\
\midrule
\multicolumn{5}{@{}l}{\emph{Proposed model}} \\
\textbf{Full \method{}} &
\best{\ms{-31.52}{3.40}} &
\best{\ms{-90.89}{26.10}} &
\ms{96.37}{3.97} &
\secondbest{\ms{.990}{.176}} \\
\midrule
\multicolumn{5}{@{}l}{\emph{Alternative uses of the same budget}} \\
Continue archive search &
\ms{-38.84}{4.22} &
\ms{-122.20}{36.20} &
\ms{100.31}{3.89} &
\ms{1.228}{.229} \\
Procedural candidates only &
\ms{-47.61}{7.63} &
\ms{-185.46}{58.43} &
\ms{102.69}{4.18} &
\ms{1.765}{.449} \\
HPWL-gradient refinement &
\ms{-50.81}{7.32} &
\ms{-212.52}{52.47} &
\best{\ms{93.05}{2.26}} &
\ms{1.840}{.331} \\
Timing-proxy gradient &
\ms{-39.35}{5.15} &
\ms{-136.24}{43.21} &
\ms{97.18}{4.03} &
\ms{1.225}{.219} \\
\midrule
\multicolumn{5}{@{}l}{\emph{Feedback construction}} \\
Proxy-only archive &
\ms{-43.16}{5.73} &
\ms{-165.34}{47.29} &
\ms{99.79}{3.16} &
\ms{1.398}{.310} \\
Remove path feedback &
\ms{-36.76}{5.21} &
\ms{-118.96}{36.19} &
\ms{98.10}{3.34} &
\ms{1.058}{.224} \\
Remove crowding mass &
\ms{-33.37}{4.35} &
\ms{-102.12}{30.04} &
\secondbest{\ms{95.30}{4.22}} &
\ms{1.328}{.293} \\
\midrule
\multicolumn{5}{@{}l}{\emph{Initialization and feasibility}} \\
Without procedural initialization &
\ms{-49.87}{8.88} &
\ms{-192.65}{88.16} &
\ms{104.21}{5.04} &
\ms{1.812}{.513} \\
Remove geometry projection &
\secondbest{\ms{-32.83}{3.44}} &
\secondbest{\ms{-95.90}{33.70}} &
\ms{97.58}{3.74} &
\best{\ms{.987}{.228}} \\
\bottomrule
\end{tabular}
}
\end{table}
}

\subsection{Experimental Setup}
\label{sec:experimental-setup}

\paragraph{Circuits and exposure}
Geometry pretraining and routed feedback use
\texttt{ethernet}, \texttt{VeriGPU}, \texttt{isa\_npu}, \texttt{mor1kx},
\texttt{vga\_lcd}, \texttt{ariane81}, \texttt{bp\_fe38},
\texttt{bp\_be12}, \texttt{bp68}, \texttt{bp\_multi}, \texttt{bp\_multi57}, and
\texttt{swerv\_wrapper43}.
\texttt{dft68} and \texttt{or1200} are reserved for validation.
Tests cover held-out designs from the Ariane, BlackParrot, and SweRV families
(Table~\ref{tab:chipbench}) and cross-family transfer to ICCAD2015 circuits Superblue7/10/16/18.
The split is frozen before training.
Input graphs retain macros, fixed terminals,
constraints, and 256 standard-cell connectivity clusters, omitting movable
reference coordinates.
Cluster centers remain fixed at normalized zero (the die center).
The design token contains graph counts, mean degree, node-type fractions,
die-normalized size and area statistics, and path-weight mean and standard
deviation (both zero for unseen circuits).
\paragraph{Training and budget}
Ten paired rounds require \(B_R=40\) post-GRT calls
per training circuit, totaling 480 per model. We train three models
independently with different seeds. Checkpoints, acquisition, \(K_g,K_R\), and
refinement settings are selected using only the validation circuits.
The denoiser uses two two-layer, 256-wide graph blocks with
four-head attention and path-condition dropout \(p_{\rm drop}=0.1\).
Each iteration uses 500 Adam updates at learning rate
\(3\times10^{-5}\), with up to eight records per batch. Generation uses 20 ancestral
steps, and refinement uses eight posterior-mean steps from \(t_s=0.35\).

\deferrediccadtable

\paragraph{Baselines and selection}
Baselines are DREAMPlace 4.0 (DP4)~\cite{liao2023dreamplace4},
AutoDMP~\cite{agnesina2023autodmp},
MaskPlace (MP)~\cite{lai2022maskplace},
LaMPlace (LP)~\cite{geng2025lamplace},
ChipDiffusion (CD)~\cite{lee2024chip},
DiffPlace (DF)~\cite{trung2025diffplace}, and
FlowPlace (FP)~\cite{xie2026flowplace}.
DP4, AutoDMP, MP, and LP use native placements.
All methods undergo OpenROAD post-route evaluation. CD, DF, FP, and both
\method{} (SP) modes share caps of \(K_g=K_R=K=16\) preregistered sampling
attempts and physical evaluations per design and seed. Pre-evaluation rejections
count only toward \(K_g\), and every dispatched evaluation, including failures,
counts toward \(K_R\). For these methods, Table~\ref{tab:chipbench} and
Table~\ref{tab:iccad}'s \(K=16\) columns report selected placements.
Table~\ref{tab:iccad}'s \(K=1\) columns report first preregistered draws before proxy ranking, including failures.
The same \(K=16\) budget and selection apply to Table~\ref{tab:mechanism}.
For each method, design, and seed, we negate WNS and TNS and
min-max normalize the four objectives over successful evaluations, mapping
constant objectives to zero. We report all four metrics from the nondominated
candidate minimizing the largest normalized objective. Equal weights are fixed on validation, with ties broken
by normalized objective sum and then dispatch order.
Runs without a successful
evaluation are failures. Learned baselines use released checkpoints or training
configurations without test-circuit fine-tuning. LaMPlace's training
split includes Superblue7/10.

\paragraph{Evaluation, hardware, and statistics}
Table~\ref{tab:chipbench} reports OpenROAD post-route signoff timing (ns), routed wirelength,
and routing utilization using Nangate45 typical libraries, design SDC
constraints, and post-route parasitics.
Across all tables, rWL is in $10^6\,\mu\mathrm{m}$ ($1\,\mathrm{m}$), and
Cong. is total routing demand divided by total capacity~\cite{wang2025chipbench}.
Tables~\ref{tab:iccad} and~\ref{tab:mechanism} use the same OpenROAD flow
with ICCAD2015 early and late libraries, and they report TNS in
$10^{6}\,\mathrm{ps}$ and WNS in $10^3\,\mathrm{ps}$.
DREAMPlace and model inference use one NVIDIA RTX A6000 GPU
(48\,GB). OpenROAD runs on two Intel Xeon Gold 5218R CPUs with
64\,GB RAM, allowing at most two concurrent eight-core OpenROAD workers.
Means and standard deviations cover the three \method{}
models, three generation seeds for released models, and three runs for other baselines.

\subsection{Routed Evaluation \texorpdfstring{on ChiPBench}{on ChiPBench}}

On the six held-out designs in Table~\ref{tab:chipbench},
DREAMPlace~4.0$\rightarrow$\method{} refinement obtains the best mean post-route WNS
on four designs and TNS on five. It also achieves the lowest mean rWL on
Ariane-136 and BP-BE and ties FlowPlace on SweRV. Post-route estimated power
stays within 2\% of DREAMPlace~4.0 and post-flow cell area within 1\%.
Relative to DREAMPlace~4.0, refinement improves both timing means on all six
designs. However, refinement does not give the lowest mean congestion on
any design, and it exceeds the congestion of DREAMPlace~4.0 on three. On
Ariane-136, mean WNS improves from \(-1.34\) to \(-0.80\)~ns while congestion
rises from 0.254 to 0.293.

\subsection{Generalization to ICCAD2015}

\begin{figure}[h]
\centering
\makebox[\columnwidth][l]{\includegraphics[width=1.021749\columnwidth]{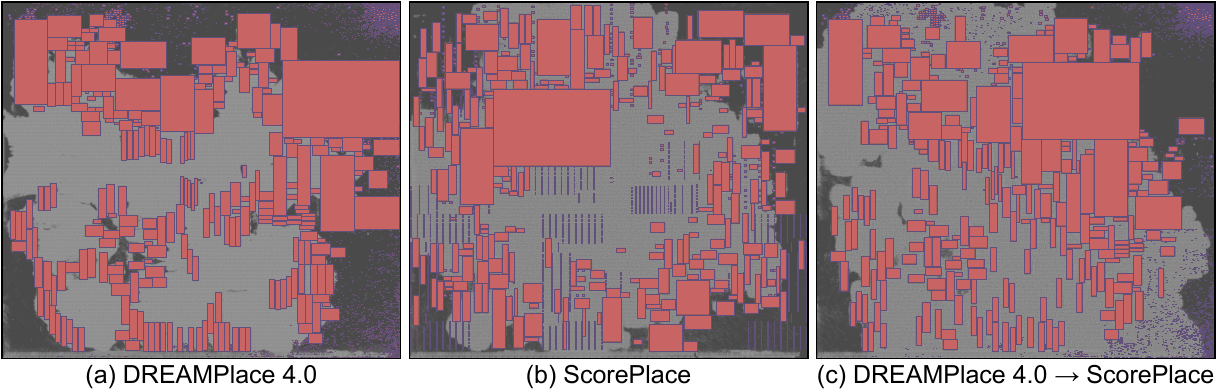}}
\caption{Macro placements on unseen Superblue7 by (a) DREAMPlace 4.0,
(b) direct \method{}, and (c) \method{} refinement of (a).}
\label{fig:placement}
\end{figure}

Table~\ref{tab:iccad} and Fig.~\ref{fig:placement} apply the ChiPBench-trained \method{}
models to ICCAD2015. With \(K{=}16\), refinement gives the best mean
WNS, TNS, and congestion on Superblue10/16/18, and both \method{} modes
improve mean WNS and TNS over DREAMPlace~4.0 on all four circuits. LaMPlace leads WNS
and TNS on Superblue7, which is included in its training split.

\setlength{\intextsep}{3pt}

\subsection{Ablation Studies}

Table~\ref{tab:mechanism} examines the contributions of learned
generation and measured-feedback training on Superblue16 under matched evaluation caps,
using direct \method{} (Table~\ref{tab:iccad}) as the full model.
Archive search adaptively evaluates procedural placements from an empty
target-circuit history using post-route OpenROAD feedback,
whereas the procedural-only control omits adaptive
search. Neither trains a model. Gradient controls refine procedural
placements using HPWL or path-weighted HPWL.
Relative to continued archive search, full \method{} reduces WNS and TNS
violations by 18.8\% and 25.6\%. HPWL-gradient refinement yields the lowest rWL,
yet full \method{} reduces its WNS and TNS violations by 38.0\% and 57.2\%,
which motivates feedback beyond wirelength.

\deferredmechanismtable

Proxy-only training uses placement proxies for both archive
retention and weighting. Full \method{} reduces the WNS and TNS violations
of this variant by 27.0\% and 45.0\%, which supports learning from measured
outcomes. Although unseen circuits receive a zero path condition, full \method{} still
reduces the violations of the variant trained without path feedback by
14.3\% and 23.6\%.
Replacing procedural initialization with samples from the randomly initialized
model causes the largest component degradation, whereas removing crowding
or geometry projection changes mean WNS and TNS by less than one standard
deviation.

We budget 1,440 post-GRT calls for the three models and
192 for the budget study in Fig.~\ref{fig:budget_saturation}, each typically taking 5 to 12~min. At inference, generation and geometry handling take 1.2~s per
candidate, and selection uses up to 16 post-route evaluations per design,
seed, and mode.

\section{Conclusion}
\label{sec:conclusion}

\method{} learns a graph-conditioned score of a diffusion-smoothed, evaluator-induced
distribution over self-generated macro placements. When the frozen models
refine DREAMPlace~4.0 placements, mean post-route WNS and TNS improve on all six
unseen ChiPBench designs and all four ICCAD2015 circuits. Under matched
evaluation caps on Superblue16, direct generation reduces WNS and TNS
violations by 18.8\% and 25.6\% relative to continued archive search.
\method{} is currently limited to macro-only generation, costly
downstream implementation during archive construction, deterministic macro
legalization, and evaluation on open benchmark libraries. Future work could combine it with constraint-preserving mixed-size
generation and extend its target distribution with multi-corner timing and
detailed-routing feedback from advanced-node process design kits.

\clearpage
\balance
\bibliographystyle{IEEEtran}
\bibliography{references}

\end{document}